\documentclass[11pt]{template}
\usepackage{etoolbox}
\usepackage{multirow}
\usepackage{marvosym}

\renewcommand{\absfont}{\linespread{1.2}\fontsize{11}{13.2}\selectfont}
\hypersetup{colorlinks=true,linkcolor=compassblue,citecolor=compassblue,urlcolor=compassblue,
 pdftitle={Sage-Interaction, an Omni Interaction Model with Agentic Task Delegation},
 pdfauthor={Sage-Interaction Team}}
\definecolor{darkblue}{rgb}{0, 0, 0.5}
\definecolor{citeblue}{rgb}{0.35, 0.62, 0.88}
\hypersetup{colorlinks=true, citecolor=citeblue, urlcolor=citeblue, linkcolor=darkblue}

\newcommand{\projecturl}{https://github.com/InternLM/Sage-Interaction}

\makeatletter
\patchcmd{\maketitle}{\rule{\textwidth}{1pt}}{\rule{\linewidth}{1pt}}{}{}
\makeatother

\vspace{-5mm}
\title{Sage-Interaction, an Omni Interaction Model with Agentic Task Delegation}
\vspace{-5mm}
\author{ Luxin Xu$^*$, Zhiqiu Zhang$^*$, Song Dai$^*$, Futing Wang$^*$, Yingpeng Ma$^*$, Yun Luo$^{\dagger}$\textsuperscript{\Letter}
, Yansong Shi, Haodi Lei, Changlian Ma,  Yuhan Zhu, Xuyang Hu, Yang Yang, Qi Zhang, Yafu Li\textsuperscript{\Letter}, Tong Zhu\textsuperscript{\Letter}, Limin Wang\textsuperscript{\Letter}, Yu Cheng\textsuperscript{\Letter} 
 \\ Sage-Interaction Team, Shanghai AI Lab.  \hspace{2mm} $^*$ Equal Contribution.  \hspace{2mm} $^\dagger$ Project Lead, luoyun1@pjlab.org.cn.
 \\ Project: \href{\projecturl}{\projecturl} \hspace{5mm} Huggingface: \href{https://huggingface.co/internlm/Sage-Interaction/}{internlm/Sage-Interaction} \\
}
\vspace{-19mm}
\correspondingauthor={}

\vspace{-3mm}
\vspace{-5mm}
\begin{abstract}
Assistants for everyday life and scientific work must engage with users in real time while carrying out tasks that can take substantially longer than a conversational response. We present Sage-Interaction, an interaction omni-model that combines full-duplex communication with agentic task delegation through asynchronous background execution.
To train Sage-Interaction, we develop a role-playing multi-agent system that generates interaction data from real-world scenarios, such as travel planning and scientific calculation. We further introduce an asymmetric objective for audio-video supervision to account for denser audio signals and sparser video signals. At inference time, a real-time frontend delegates longer-running tasks to a backend while continuing to interact with the user; the frontend then incorporates returned results into the ongoing conversation. Across full-duplex audio evaluations, Sage-Interaction achieves state-of-the-art performance on FD-Bench V1.5 with an aggregate score of 80.73 and a turn-taking latency of 1.29 seconds. It also achieves strong performance on streaming video understanding, leading open-source video models. On agentic tasks, it achieves state-of-the-art delegation F1 on Daily Delegation, with a time-to-speech latency of 1.02 seconds.

\end{abstract}

\begin{document}
    \maketitle
\begin{figure}[hp]
    \centering
    \includegraphics[width=0.97\linewidth]{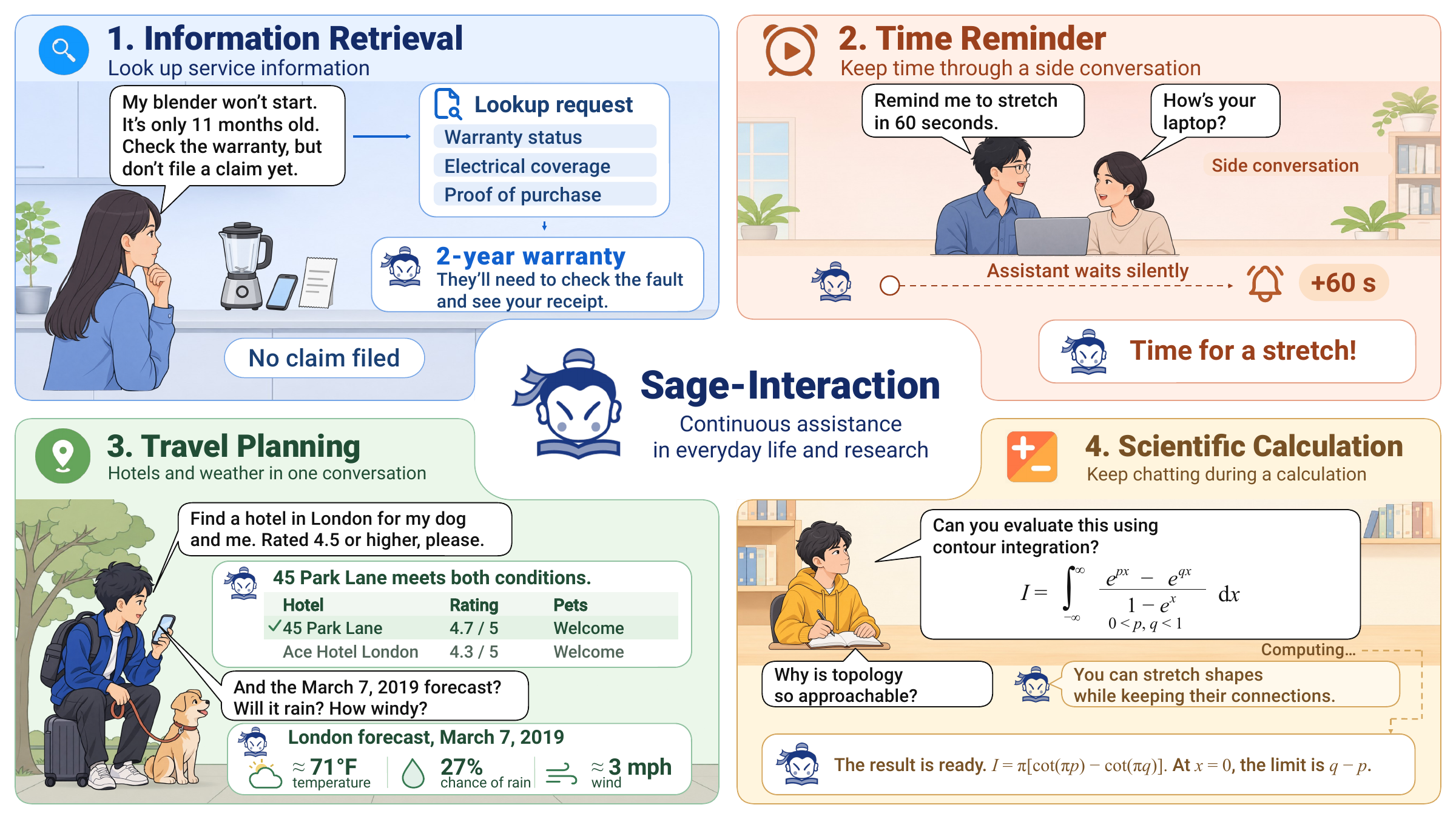}
    \caption{Representative interaction scenarios for Sage-Interaction, spanning information retrieval, reminders, travel planning and scientific calculation.}
    \label{fig:placeholder}
\end{figure}

\section{Introduction}
\label{sec:introduction}

An assistant in everyday life or scientific work must do more than answer isolated questions. A user may ask for a task to be completed during a spoken conversation, add context while the work is underway, or refer to an event unfolding in a live video stream, which means the assistant must remain attentive to the user and the environment while supporting work whose execution may extend beyond the next response~\citep{cui2026minicpmo45,venusteam2026realtimevenus}. Connecting these demands is essential for moving from conversational assistance to task-oriented collaboration.

The interaction-model perspective offers a useful formulation of this problem. Thinking Machines Lab describes interaction models as models that continuously perceive and respond across audio, video, and text, with interaction learned as part of the model itself~\citep{thinkingmachines2026interaction}. This perspective also connects real-time interaction with asynchronous background computation. An interaction model can delegate work that requires sustained reasoning or tool use while continuing to engage with the user~\citep{joyaiinteraction,venusteam2026realtimevenus}.
 Building on these concepts, we study how to connect an ongoing audio-visual duplex interaction to background task execution.

In this study, we introduce \textbf{Sage-Interaction}, an omni interaction model trained on MiniCPM-o 4.5~\citep{cui2026minicpmo45}. It combines full-duplex interaction with \emph{agentic task delegation}: the model can submit a task for asynchronous execution while continuing to converse with the user and process incoming observations. When the delegated work is complete, its results can be brought back into the ongoing interaction, allowing the assistant to remain responsive while longer tasks proceed in the background. At inference time, Sage-Interaction operates within a coordinated frontend-backend system. The frontend model handles real-time interaction and delegates longer-running tasks to a backend model. 

To construct training data for Sage-Interaction, we develop a role-playing multi-agent system grounded in real-world scenarios. Seed examples describe tasks such as information retrieval, reminders, travel planning, scientific calculation, safety monitoring, and laboratory assistance. For each scenario, we construct a corresponding environment to provide relevant context and support coherent, context-grounded interactions among the agents. This process generates large-scale interaction trajectories for training the model to identify tasks suitable for delegation, hand them off, and use their results in subsequent conversation. We also introduce an asymmetric objective for audio-video supervised training that accounts for the denser audio supervision and sparser video supervision, enabling both modalities to contribute to learning.

In evaluation, Sage-Interaction achieves an interaction quality score of 80.73 on FD-Bench V1.5~\citep{fdbenchv15}, outperforming the evaluated open- and closed-source full-duplex systems, including Moss-Live~\citep{openmoss2026mosslive} and Realtime-Venus~\citep{venusteam2026realtimevenus}. Its turn-taking latency on FD-Bench V1~\citep{fdbenchturntaking} is 1.29 seconds, on par with leading systems, and it maintains conversational continuity when handling user interruptions, background speech, and situations in which the user is speaking with another person. For streaming video understanding and proactive response, Sage-Interaction performs among the leading open models of comparable scale. It scores 41.1 on OmniVideoBench~\citep{omnivideobench} and 40.5 on LVOmniBench~\citep{lvomnibench}, leading the listed systems on both benchmarks. On agentic tasks, Sage-Interaction achieves state-of-the-art delegation F1 on Daily Delegation. Its time-to-speech latency is 1.02 seconds, slightly longer than GPT-Realtime-2.1~\citep{openai2026realtime21} (0.92 seconds) but substantially shorter than Moss-Live (1.33 seconds). 

Our work brings together three capabilities that address complementary aspects of ongoing assistance.
\begin{itemize}
    \item  We introduce \textbf{Sage-Interaction}, an omni interaction model built on MiniCPM-o 4.5 and deployed within a coordinated frontend-backend system. It seamlessly unifies real-time, full-duplex audio-visual conversation with asynchronous task delegation, enabling the assistant to offload long-horizon reasoning or tool use without interrupting ongoing user engagement.
    \item  We develop an environment-grounded, role-playing multi-agent pipeline to synthesize large-scale interaction trajectories across diverse everyday and scientific calculation. Furthermore, we propose an asymmetric audio-video training objective to balance dense audio supervision against sparse video signals.
    \item Extensive evaluations demonstrate that Sage-Interaction achieves state-of-the-art interaction quality on FD-Bench V1.5 (80.73) with competitive latency and strong delegation performance, leads comparable open-source models on streaming video benchmarks.
\end{itemize}

\section{Related Work}
\label{sec:related-work}

\paragraph{Omni and Real-Time Models.}
Closed-source services have expanded real-time interaction through hosted omni and speech models. Qwen3.5-Omni provides realtime endpoints for audio and visual input, audio output, and tool use~\citep{qwen2026qwen35omni}. OpenAI's GPT-Realtime series supports streaming speech-to-speech conversation, configurable reasoning, and tool use, with image input available on some versions~\citep{openai2026realtime}. Google's Gemini Live API supports continuous audio and visual interaction, interruption handling, and tool use~\citep{google2026geminilive}. Doubao Seeduplex is an end-to-end full-duplex speech model designed for low-latency dialogue and natural handling of interruptions~\citep{volcengine2026seeduplex}. These services demonstrate strong real-time capabilities, but their model weights and training recipes are not publicly released for independent reproduction.

Open-weight models and research systems provide complementary foundations for studying real-time interaction. Qwen3-Omni~\citep{xu2025qwen3omni} integrates perception and generation across text, audio, images, and video through a mixture-of-experts architecture. Moshi~\citep{defossez2024moshi} models user and assistant speech as parallel streams, enabling overlapping speech without an explicit alternation of turns. MiniCPM-o 4.5~\citep{cui2026minicpmo45} extends omni interaction to full-duplex audio and video with Omni-Flow, aligning inputs and outputs on a shared temporal axis. Interaction systems such as JoyAI-VL-Interaction~\citep{joyaiinteraction} and Realtime-Venus~\citep{venusteam2026realtimevenus} add live visual interaction and background delegation through system-level coordination. Intern-Interaction builds on MiniCPM-o 4.5 and focuses on combining full-duplex conversation with agentic task delegation and stronger streaming video understanding.

\textbf{Interaction Models.}
Interaction models treat the timing and coordination of perception, response, and action as model capabilities. Thinking Machines Lab~\citep{thinkingmachines2026interaction} develops this perspective with a time-aware model that processes audio, video, and text in short micro-turns. A separate asynchronous model handles sustained reasoning, tool use, and longer tasks while the interaction model remains engaged with the user and incorporates returned results.
JoyAI-VL-Interaction~\citep{joyaiinteraction} explores a vision-first approach with an 8B-scale model that chooses whether to remain silent, respond, or delegate while observing a continuous video stream. Realtime-Venus~\citep{venusteam2026realtimevenus} combines full-duplex interaction with asynchronous delegation through two 9B frontends based on MiniCPM-o 4.5. 

These works establish continuous interaction and background execution as closely connected components of an assistant. Sage-Interaction follows this direction with an omni interaction model trained on MiniCPM-o 4.5, focusing on agentic task delegation during full-duplex conversation in everyday and scientific assistance, together with stronger streaming video understanding and delegation grounded in live visual context.

\section{Training Data}
\label{sec:training-data}



We curate and synthesize audio interaction data comprising 51.2k dialogue instances for full-duplex conversation and agentic delegation. We also curate 877.2k video annotation instances for video understanding, proactive interaction, and visually grounded assistance. Table~\ref{tab:training-data} summarizes these collections.

\begin{table*}[t]
\small
\centering
\setlength{\tabcolsep}{5pt}
\renewcommand{\arraystretch}{1.12}
\begin{tabularx}{\textwidth}{@{}l >{\raggedright\arraybackslash}p{0.30\textwidth} r >{\raggedright\arraybackslash}X@{}}
\toprule
\textbf{Modality} & \textbf{Category} & \textbf{Size} & \textbf{Role} \\
\midrule
\multirow{5}{*}{Video} & Proactive video interaction & 358.1k & Event-triggered responses and localization \\
 & Offline video/AV understanding & 273.4k & Video and AV comprehension \\
 & Online video understanding & 193.1k & Streaming video QA \\
 & Visual delegation & 27.2k & Visually grounded delegation \\
 & Scientific video assistance & 25.5k & Scientific QA and procedure tracking \\
\midrule
\multirow{8}{*}{Audio} & \multicolumn{3}{l}{\textbf{Full-Duplex Interaction}} \\
 & Conversational speech and QA & 9.1k & Voice assistance and QA \\
 & Turn taking and pause handling & 4.9k & Turn completion and pause handling \\
 & Talking to others and background speech & 5.2k & Addressee recognition and speech filtering \\
\cmidrule(l){2-4}
 & \multicolumn{3}{l}{\textbf{Agentic Delegation}} \\
 & Multi-agent role-playing synthesis & 17.6k & Task handoff and result reporting \\
 & Environment-grounded rollouts & 8.0k & Asynchronous execution and recovery \\
 & TimeSpeak & 6.4k & Timers and reminders \\
\bottomrule
\end{tabularx}
\caption{Composition of interaction data by modality, category, and training role. Audio data comprises full-duplex interaction and agentic delegation; video data covers understanding, proactive interaction, and grounded assistance. Sizes are reported in thousands of dialogue instances for audio and selected annotation instances for video.}
\label{tab:training-data}
\end{table*}

\subsection{Duplex Audio Data}

We curate conversational speech and construct synthetic interactions to train continuous full-duplex dialogue, turn taking, pause handling, and responses to overlapping speech.

\textbf{Conversational Speech and Question Answering.}
We use StreamAudio-2M~\cite{streamaudio}, Everyday Conversations~\cite{everydayconversations}, and the training split of WebQuestions~\cite{webquestions}, yielding 6{,}911 dialogues, 1{,}367 dialogues, and 799 complete question--answer pairs, respectively. We screen for factual consistency and naturalness, and normalize text for speech while preserving its meaning. Selected Everyday Conversations dialogues retain their original wording.



\textbf{Interaction Data.}
Following prior work on conversational turn-taking~\cite{fdbenchturntaking}, we construct a unified interaction dataset to handle realistic acoustic and conversational dynamics, including temporary mid-utterance pauses, off-task side speech directed at bystanders, and overlapping background speech. Specifically, the collection comprises 4{,}939 pause-handling dialogues (3{,}140 base dialogues and 1{,}799 variants) that teach the assistant to hold its response until a request is complete, alongside 2{,}245 side-speech dialogues (1{,}000 single-turn and 1{,}245 multi-turn) and 3{,}000 dialogues augmented with 8{,}287 background-speech events. 

\phantomsection
\textbf{Speech Construction and Temporal Alignment.}
\label{par:speech-construction}
We adapt DuplexGen~\cite{duplexgen} for text normalization, consistent role voices, speech synthesis, and timeline construction. Speech synthesis uses Qwen3-TTS~\cite{qwen3tts}, while independent transcription checks use Qwen3-ASR~\cite{qwen3asr} and Whisper~\cite{radford2023whisper}. Detected errors are repaired, regenerated, or excluded. Audio and text are aligned on a shared clock that preserves pauses, overlaps, task submission, and result availability; assistant audio is kept separate from the input stream.

\subsection{Agentic Delegation Data}

Our delegation data targets three connected abilities: deciding when to delegate, maintaining conversation while work is pending, and incorporating results when they arrive. We cover everyday assistance, scientific computation, and timed tasks through multi-agent role-playing synthesis, environment-grounded rollouts, and TimeSpeak episodes.

\textbf{Multi-Agent Role-Playing Synthesis.}
We develop a multi-agent role-playing framework that constructs complete dialogues around source-supported goals and facts. The \textbf{user} requests help or changes a requirement; the \textbf{frontend assistant} clarifies, answers directly, or delegates; and the \textbf{backend executor} returns a result or execution status. The frontend then uses this feedback to continue the conversation. Authoring agents compose these interactions, while independent reviewing agents check that requests are self-contained, responses use information available at the corresponding turn, and the dialogue remains factually consistent and natural. Frontend actions are serialized as \texttt{listen}, \texttt{speak}, and \texttt{delegate}, with backend results inserted as messages at their recorded availability times.

Daily-task seeds come from SGD~\cite{rastogi2020sgd}, Taskmaster~\cite{byrne2019taskmaster}, ABCD~\cite{chen2021abcd}, and MultiWOZ~2.2~\cite{zang2020multiwoz22}. Scientific seeds include questions and procedures from SciQ~\cite{sciq}, SciEval~\cite{scieval}, TextbookReasoning~\cite{textbookreasoning}, MATH~\cite{hendrycksmath}, and SciRecipe~\cite{scirecipe}. The collection contains 5{,}000 daily-task and 12{,}552 scientific dialogue instances with synthesized speech.

\textbf{Environment-Grounded Rollouts.}
To capture asynchronous task execution, we generate rollouts within scenarios that specify service facts and available operations. These rollouts cover delayed returns, empty results, execution errors, missing information, revised requests, and successive delegations, requiring the frontend to track pending tasks and respond to changes in execution state. MiniMax-M3.1-Flash~\cite{minimaxm31flash} produces 1{,}699 straightforward and 3{,}300 challenging dialogues; DeepSeek-V4.1-Flash~\cite{dsv4.1flash} supplies real backend responses for 3{,}000 asynchronous adaptations of existing scientific dialogues. We retain actual model outputs in both collections and use measured completion times to determine result availability in the DeepSeek episodes. Rule-based checks and independent review assess consistency between requests, backend results, and subsequent frontend responses.

\textbf{TimeSpeak.}
We construct 6{,}400 TimeSpeak episodes for timers, reminders, and time-dependent actions, requiring the frontend to keep track of timed requests while continuing the conversation. We combine task templates with public dialogue material, including OpenAssistant~\cite{kopf2023oasst} and Everyday Conversations~\cite{everydayconversations}. The frontend acknowledges and delegates the timed request, handles activity-relevant exchanges during the wait, and delivers the reminder at the specified event time. After speech synthesis, timing is recalibrated against actual audio durations to preserve the intended deadlines and response order.

All delegation dialogues use the shared 

\subsection{Video Data}

We curate video data for proactive interaction, offline and online video
understanding, visual delegation, and scientific assistance. After applying
dataset-specific sampling fractions, the video sampling pool contains
877{,}231 annotation instances per epoch. Table~\ref{tab:training-data}
summarizes the composition of this pool by training role.

\textbf{Proactive Video Interaction.}
We use 358{,}075 instances to train event-triggered responses and temporal
localization. These instances come from OneStreamer-1M~\cite{onestreamer},
JoyAI-VL-Interaction~\cite{joyaiinteraction}, and
Streamo-Instruct-465K~\cite{streamo}. We supplement these datasets with
selected TimeLens-100K~\cite{timelens} examples converted to a proactive
temporal localization format. To train proactive responses in laboratory videos, we draw on datasets with
experimental step annotations, including FineBio~\cite{finebio},
PhysLab~\cite{physlab}, ProBio~\cite{probio}, and ExpVid~\cite{expvid}.
We reformat these examples and synthesize timestamps to train the model to
recognize experimental steps and provide timely reminders. 

The original assistant responses in the proactive video interaction data were too long for real-time speech output. We therefore split the response texts into shorter segments to match the output token lengths of our speech data. We also use MOSS-TTS v1.5~\cite{gong2026mosstts} to synthesize spoken assistant responses for 90.3k Streamo instances to train the model to respond in speech during proactive video interactions.

\textbf{Offline and Online Video Understanding.}
For offline video and audio-visual comprehension, we use 273{,}409
instances from OmniVideo-100K~\cite{omnivideo100k}, AVDC~\cite{avdc},
ASID-1M~\cite{asid1m}, and the StreamOV~\cite{streamov} training set.
For online video understanding, we select 193{,}102 instances from
StreamForest~\cite{streamforest} and VST~\cite{vst} to train question
answering over streaming video.

\textbf{Visual Delegation.}
We construct 27{,}186 instances from the delegation subset of
JoyAI-VL-Interaction. We remove questions that can be answered directly
without invoking the backend and use DeepSeek-V4.1-Flash~\cite{dsv4.1flash}
to rewrite verbose question--answer pairs for interactive training. We also construct
delegation examples from SciVideoBench~\cite{scivideobench}, using the original
reference answers to write the responses returned by the backend. We include
selected examples from ExpVid and SciVideoBench as offline video
question--answering data. Together, these sources contribute 25{,}459
instances to the video sampling pool.


\section{Training Recipe}
\label{sec:training-recipe}

Sage-Interaction is initialized from MiniCPM-o 4.5 and retains the backbone's inference modes and existing special tokens. We introduce \verb+<|delegate|>+ as a duplex action token that triggers delegation to a background model. To initialize its input embedding, we take the input embedding of the chunk-end token \verb+<|chunk_eos|>+ and extract its component orthogonal to the \verb+<|speak|>+ input embedding. We scale this component to \(0.3\) times the norm of the speak embedding and add it to the speak embedding.

\begin{figure}[h]
\begin{tcolorbox}[
  colback=gray!5!white,
  colframe=gray!75!black,
  title={Multimodal Duplex Format}
]
\small
\begin{verbatim}
<unit><image>./</image><audio>./</audio><|listen|></unit>
<unit><image>./</image><audio>./</audio>
<|speak|>The light is green.<|turn_eos|><|chunk_eos|></unit>
<unit><image>./</image><audio>./</audio>
<|delegate|>{"query":"Look up today's weather forecast for Shanghai."}
<|chunk_eos|></unit>
\end{verbatim}
\end{tcolorbox}
\caption{Duplex format. The model receives successive
\texttt{<unit>} blocks in stream order without explicit timestamp tokens.
Each unit receives visual and audio embeddings at the corresponding
placeholders. The model first emits \texttt{<|listen|>} to keep
listening, then emits \texttt{<|speak|>} to report.
In the third unit, the model emits \texttt{<|delegate|>}
followed by a structured request to the backend.}
\label{fig:duplex-video-format}
\end{figure}

We freeze the vision and audio encoders and perform full-parameter supervised fine-tuning of the resampler and language model. For examples with speech output, we also train the TTS decoder and stop gradients from the TTS loss at the decoder's inputs. This training builds on the backbone's interaction capabilities to strengthen full-duplex dialogue and audiovisual interaction and to support delegation of specialized tasks to background models.

Following the MiniCPM-o 4.5 conventions, we use the duplex-format for speech and proactive video data, and the chat-format for offline and online video understanding data.

\subsection{Training Objective}

Training mixes duplex speech, video proactive, and chat-format omni video understanding data. We apply the appropriate objective to each microbatch and accumulate gradients over the global batch before updating the model.

For chat-format omni video understanding examples with text-only targets, we use standard cross-entropy loss as the primary objective.
For duplex-format data, the model must learn when to start and end a response and how to handle pauses and interruptions. In proactive video interaction, it typically listens until a relevant visual cue calls for a response. We use distinct objectives to align these differences in response frequency and timing.

\textbf{Duplex speech interaction.}
Let \(\mathcal I\) denote all supervised next-token positions in a microbatch, including ordinary text, delegation payloads, end markers, and action tokens. Let \(\mathcal A\subseteq\mathcal I\) denote the positions whose target is \verb+<|listen|>+, \verb+<|speak|>+, or \verb+<|delegate|>+. At each position \(i\in\mathcal I\), \(y_i\) is the target token and \(p_i\) is its probability under the full-vocabulary softmax. The speech objective \(\mathcal L_{\mathrm{speech}}\) combines weighted cross-entropy over \(\mathcal I\) with an action classification term over \(\mathcal A\).
\begin{equation}
  \mathcal L_{\mathrm{speech}}
    = \frac{\sum_{i\in\mathcal I} w_i(-\log p_i)}
           {\sum_{i\in\mathcal I} w_i}
      + 4\,\mathcal L_{\mathrm{act}} .
\end{equation}
We assign weights of \(1\), \(5\), and \(30\) to the \verb+<|listen|>+, \verb+<|speak|>+, and \verb+<|delegate|>+ , respectively. The  weight of \verb+<|speak|>+  is \(10\) when the action coincides with the end of a real user utterance. Delegation payload tokens, turn-end tokens, and chunk-end tokens receive weights of \(3\), \(8\), and \(2\), respectively. Ordinary text tokens have unit weight. At positions whose target is an action token, \(\mathcal L_{\mathrm{act}}\) applies equal-weight cross-entropy to the softmax over the three action logits from the same language model.

\textbf{Proactive video interaction.}
To emphasize difficult action decisions and account for the prevalence of listening, we apply focal weighting~\cite{streamo} at action positions in \(\mathcal A\). Let \(n_c\) be the count of action class \(c\) in the microbatch and \(K\) the number of action classes present. The video objective \(\mathcal L_{\mathrm{video}}\) combines focal-weighted cross-entropy over \(\mathcal A\) with standard cross-entropy over \(\mathcal I\setminus\mathcal A\).
\begin{equation}
  \mathcal L_{\mathrm{video}}
    = \frac{1}{|\mathcal I|}\left[
        \sum_{i\in\mathcal A}\alpha_{y_i}(1-p_i)^2(-\log p_i)
        + \sum_{i\in\mathcal I\setminus\mathcal A}(-\log p_i)
      \right],
  \qquad \alpha_c = \frac{|\mathcal A|}{K n_c}.
\end{equation}
The focal term uses full-vocabulary probabilities, and \(\alpha_c\) is computed for the action classes present in each microbatch. Text tokens, including delegation payloads, receive unit weight. The video objective uses a zero coefficient for the auxiliary action classification term.

\textbf{Speech synthesis.}
For speech or video examples with aligned speech targets, we add a TTS cross-entropy term with coefficient \(1\). The TTS decoder predicts the next discrete audio codec token, including the speech end token, conditioned on the reply text and the language model's final hidden states. We normalize the summed TTS cross-entropy by the number of valid audio targets across workers and detach the conditioning hidden states so that this term updates the TTS module.

\subsection{Implementation Details}

We train on 64 NVIDIA H200 GPUs with Fully Sharded Data Parallel (FSDP) and a global batch size of 512 examples per optimizer step. We use AdamW with a peak learning rate of \(2\times10^{-5}\), a warmup over the first \(5\%\) of training steps, and cosine decay. The maximum context length is 32,768 tokens.
For duplex-format data, we sample video at 1~FPS and audio at 16~kHz and align the inputs into one-second chunks. For chat-format data, we sample video at 1~FPS, retain up to 128 frames per example, and interleave video frames with 16~kHz audio.
To better balance the proportions of speech and video examples in the
training pool, we upsample each speech dataset by a factor of 10.

\begin{figure}[t]
    \centering
    \includegraphics[width=\linewidth]{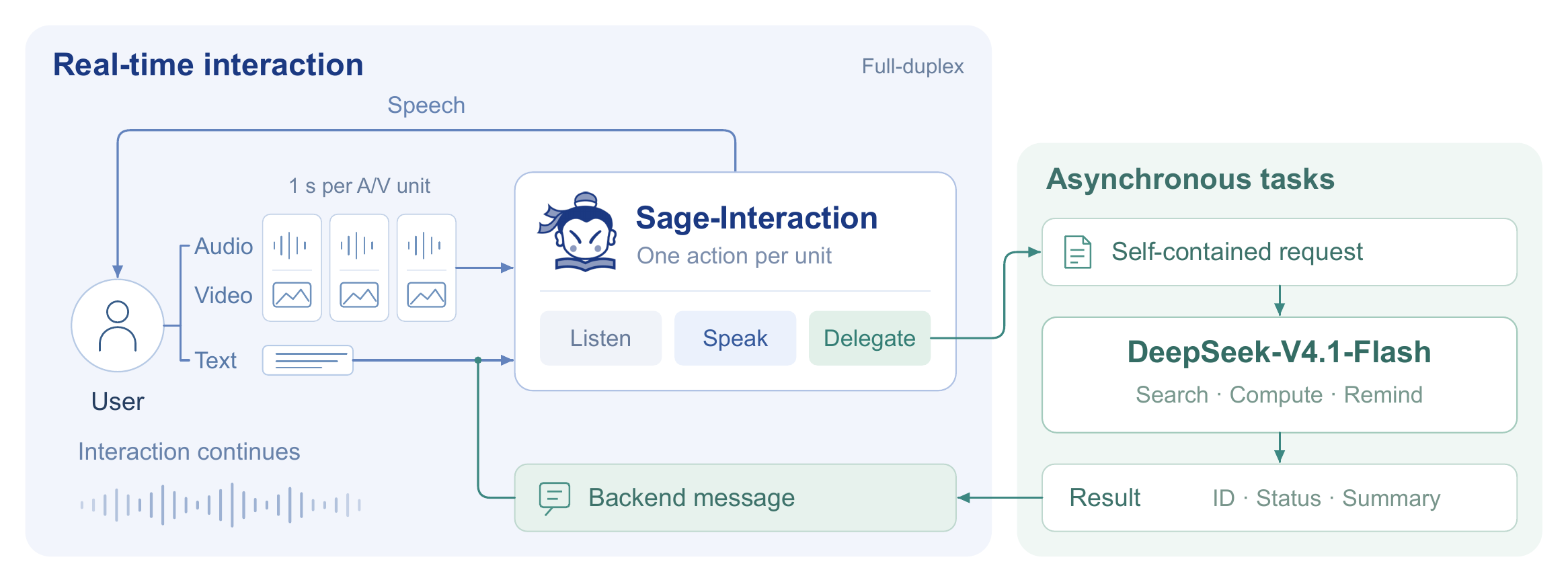}
    \caption{Interaction system of Sage-Interaction.}
    \label{fig:system}
\end{figure}

\section{Interaction System}
\label{sec:interaction-system}

%

At inference time, the system consists of two layers that run asynchronously (Figure \ref{fig:system}). The frontend is Sage-Interaction, which interacts with the user in real time. The backend is DeepSeek-V4.1-Flash~\cite{dsv4.1flash}, which carries out delegated tasks. The frontend does not pause for the backend; it continues to perceive and respond while delegated work is in progress.

\textbf{Streaming Frontend.}
The frontend consumes the input stream in one-second units, each containing the audio and visual embeddings of that interval, and selects one of three actions for each unit: \texttt{listen}, \texttt{speak}, or \texttt{delegate} (Figure~\ref{fig:duplex-video-format}). Because this decision is made at every unit, the model itself determines when to start speaking, when to yield to the user, and when to ignore backchannels or background speech.

\textbf{Delegation.}
To delegate, the frontend emits \texttt{<|delegate|>} followed by a natural-language request. The backend sees only this request rather than the conversation, so the request must contain every detail that the task requires. The system assigns each request a task identifier, drops duplicate requests, and limits the number of tasks in progress. After delegating, the frontend briefly acknowledges the request and continues listening, so the user can keep talking about other matters while the task runs.

\textbf{Result Reintegration.}
The backend returns a short, speakable result together with the task identifier and a status indicating whether the task succeeded. The system inserts the result into the frontend's context as a tool message without interrupting the input stream. The frontend then chooses a suitable moment, such as after the user finishes speaking, to report the result. If the task failed or requires more information, the frontend informs the user and asks how to proceed. For timers and reminders, the backend returns its result when the time is up, so reminders use the same mechanism.



\definecolor{resultbest}{RGB}{166,199,232}
\definecolor{resultopenbest}{RGB}{218,234,248}
\definecolor{resultmodel}{RGB}{238,246,252}
\newcommand{\rbest}[1]{\cellcolor{resultbest}\textbf{#1}}
\definecolor{resultline}{RGB}{205,205,205}
\newcommand{\ropen}[1]{\cellcolor{resultopenbest}#1}
\newcommand{\rmodel}[1]{\cellcolor{resultmodel}#1}
\begin{table}[t]
    \centering
    \begingroup
    \setlength{\tabcolsep}{2.4pt}
    \renewcommand{\arraystretch}{1.12}
    \scriptsize
    \resizebox{\linewidth}{!}{%
    \begin{tabular}{@{}l*{9}{c}@{}}
    \toprule
    & \multicolumn{2}{c}{\textbf{FD-Bench V1}} & \multicolumn{5}{c}{\textbf{FD-Bench V1.5}} & \multicolumn{2}{c}{\textbf{Knowledge}} \\
    \cmidrule(lr){2-3}\cmidrule(lr){4-8}\cmidrule(lr){9-10}
    & \multicolumn{2}{c}{\textbf{Turn-taking}} & \makecell{\textbf{User}\\\textbf{interruption}} & \makecell{\textbf{User}\\\textbf{backchannel}} & \makecell{\textbf{Background}\\\textbf{speech}} & \makecell{\textbf{Talking to}\\\textbf{others}} & \textbf{Avg} & \makecell{\textbf{Llama}\\\textbf{Questions}} & \textbf{AlpacaEval} \\
    \cmidrule(lr){2-3}\cmidrule(lr){4-8}\cmidrule(lr){9-10}
    \textbf{Model} & \textbf{TOR$\uparrow$} & \textbf{Lat. (s)$\downarrow$} & \textbf{Respond$\uparrow$} & \textbf{Resume$\uparrow$} & \textbf{Resume$\uparrow$} & \textbf{Resume$\uparrow$} & \textbf{Avg} & \textbf{Acc$\uparrow$} & \textbf{Qual./5$\uparrow$} \\
    \midrule
    \multicolumn{10}{c}{\textit{\textbf{Closed-Source}}} \\
    \midrule
    Doubao-Duplex & 98.32 & 1.39 & 27.83 & 91.84 & 38.67 & 39.33 & 49.42 & 82.47 & 4.61 \\
    \addlinespace[2pt]
    Moss-Live & 81.51 & 1.47 & 74.83 & 81.63 & 72.33 & \textbf{88.33} & 79.28 & 86.87 & 4.62 \\
    \addlinespace[2pt]
    \makecell[l]{Qwen3.5-Omni-\\plus-realtime} & \textbf{100.00} & 2.13 & 90.17 & 41.50 & 4.33 & 0.67 & 34.17 & 81.20 & 4.67 \\
    \addlinespace[2pt]
    \makecell[l]{Qwen3.5-Omni-\\flash-realtime} & \textbf{100.00} & \textbf{0.67} & 91.00 & 16.33 & 0.00 & 0.00 & 26.83 & 83.07 & 4.67 \\
    \addlinespace[2pt]
    \makecell[l]{Qwen3.8-Omni-\\flash-realtime} & 98.32 & 1.19 & \textbf{93.33} & 27.21 & 0.00 & 0.00 & 30.14 & 86.47 & 4.80 \\
    \addlinespace[2pt]
    \makecell[l]{GPT-Realtime-\\2.0 (minimal)} & 99.16 & 1.45 & 84.33 & 48.98 & 10.00 & 7.00 & 37.58 & 83.20 & 4.72 \\
    \addlinespace[2pt]
    \makecell[l]{GPT-Realtime-\\2.0 (xhigh)} & 88.24 & 2.10 & 81.17 & 80.61 & 7.00 & 9.33 & 44.53 & 89.80 & \textbf{4.94} \\
    \addlinespace[2pt]
    \makecell[l]{GPT-Realtime-\\2.1 (minimal)} & 94.96 & 1.39 & 81.67 & 54.76 & 3.00 & 6.00 & 36.36 & \textbf{91.00} & 4.93 \\
    \midrule
    \multicolumn{10}{c}{\textit{\textbf{Open-Source}}} \\
    \midrule
    Minicpm-o 4.5 & 67.23 & 2.04 & 68.17 & \textbf{96.94} & 63.33 & 49.00 & 69.36 & 80.00 & 3.53 \\
    \addlinespace[2pt]
    Gander & 63.87 & 3.16 & 54.50 & \textbf{96.94} & 83.33 & \underline{79.00} & 78.44 & 81.33 & 4.26 \\
    \addlinespace[2pt]
    \makecell[l]{Realtime-Venus-\\Audio} & 63.03 & 1.74 & 74.50 & 95.58 & 67.00 & 41.33 & 69.60 & \underline{84.67} & 3.90 \\
    \addlinespace[2pt]
    \makecell[l]{Realtime-Venus-\\Omni} & 83.19 & 2.37 & 80.33 & 85.03 & \textbf{85.67} & 64.33 & 78.84 & 80.67 & 3.77 \\
    \addlinespace[2pt]
    \rowcolor{resultbest}
    \textbf{Sage-Interaction} & \underline{84.87} & \underline{1.29} & \underline{83.00} & \textbf{96.94} & 82.00 & 61.00 & \textbf{80.73} & 83.73 & \underline{4.40} \\
    \noalign{\setlength{\aboverulesep}{0pt}}
    \bottomrule
    \end{tabular}%
    }
    \endgroup
    \caption{Full-duplex audio and knowledge evaluation. Variance terms are omitted for compactness. Bold values indicate the best result for each metric. Underlined values indicate the best result among the listed open-source systems when it is not also the overall best. Sage-Interaction uses the results reported in our evaluation. The abbreviations Lat. and Qual. refer to latency and quality, respectively. }
    \label{tab:fd-bench-results}
\end{table}

\section{Evaluation and Results}
\label{sec:evaluation}

We evaluate Sage-Interaction along three dimensions: full-duplex audio interaction, agentic task delegation, and streaming video understanding.

\subsection{Evaluation Datasets and Metrics}
\label{sec:evaluation-datasets-metrics}

For full-duplex interaction, we report the turn-taking response score (TOR) and turn-taking latency on FD-Bench V1~\citep{fdbenchturntaking}, together with the four continuity-oriented measures in FD-Bench V1.5~\citep{fdbenchv15}: responding to user interruptions, resuming after user backchannels, resuming after background speech, and resuming when the user is talking to another person. We use the mean of these four FD-Bench V1.5 measures as the aggregate duplex score. We additionally report Llama Questions~\citep{nachmani2024spectron} accuracy and AlpacaEval~\citep{alpaca_eval,chen2024voicebench} quality as knowledge-oriented reference metrics.
For agentic delegation, we report delegation F1 and response quality on Daily Delegation, and delegation F1 together with time-to-speech latency on Time Speak. 

For video evaluation, we report Charades~\citep{charades} mIoU, ProactiveVideoQA~\citep{pvqa} PAUC, and accuracy on StreamingBench~\citep{streamingbench}, Daily-Omni~\citep{dailyomni}, WorldSense~\citep{worldsense}, OmniVideoBench~\citep{omnivideobench}, and LVOmniBench~\citep{lvomnibench}. On Charades, we use a proactive evaluation protocol~\cite{thinkingmachines2026interaction} in which the model signals the start and end of the target action as the video unfolds.
We compare Sage-Interaction with its MiniCPM-o 4.5 backbone~\citep{cui2026minicpmo45} and four other models: Realtime-Venus-Omni~\citep{venusteam2026realtimevenus}, Qwen3-Omni-30B-A3B~\citep{xu2025qwen3omni}, JoyAI-VL-Interaction~\citep{joyaiinteraction}, and VideoChat3~\citep{videochat3}.

\begin{figure}[t]
    \centering
    \includegraphics[width=\linewidth]{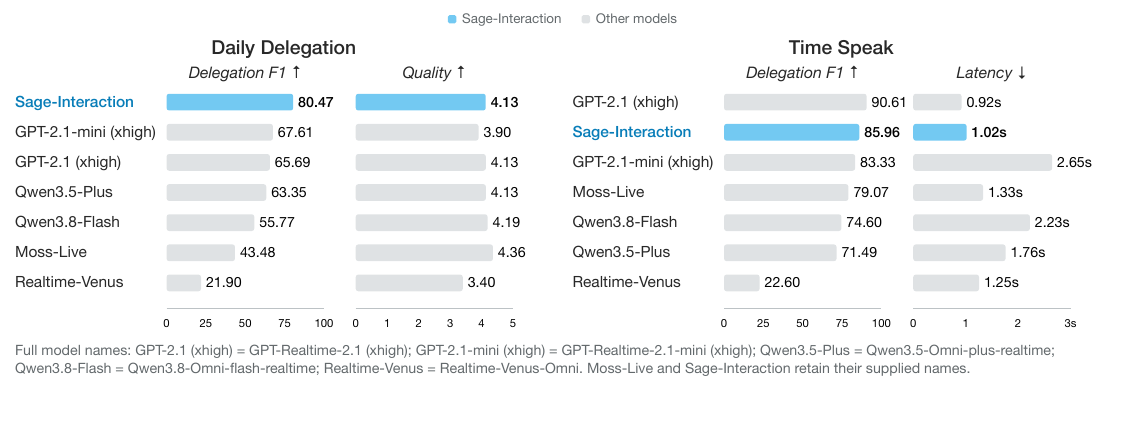}
    \vspace{-3mm}
    \caption{Agentic delegation quality and response timing. Sage-Interaction leads the Daily Delegation comparison in delegation F1 and provides a near-leading time-to-speech latency.}
    \label{fig:delegation-results}
    
\end{figure}

\subsubsection{Audio Evaluation}
\label{sec:duplex-audio-evaluation}

This evaluation measures simultaneous listening and speaking, interruption handling, backchannels, background speech, and response timing. Table~\ref{tab:fd-bench-results} shows that Sage-Interaction obtains an aggregate score of \textbf{80.73} on FD-Bench V1.5, the highest score among all evaluated systems. It outperforms the strongest competing systems in the comparison, including Moss-Live (79.28), Realtime-Venus (78.84), and MiniCPM-o 4.5 (69.36). Thus, Sage-Interaction achieves state-of-the-art full-duplex performance on FD-Bench V1.5 within the reported comparison.
In detail, Sage-Interaction scores 83.00 on user interruption response, 96.94 on user-backchannel resumption, 82.00 on background-speech resumption, and 61.00 when the user is talking to another person. These scores indicate that the model can remain engaged with the active conversation while filtering and recovering from competing speech.

On the complementary FD-Bench V1 turn-taking test, it achieves a TOR score of 84.87 with a latency of 1.29~s, which achieves the lowest latency among the listed open-source systems. This combination of high interaction quality and fast response makes the model suitable for continuous spoken interaction rather than strict one-turn-at-a-time dialogue. On the general-knowledge evaluations, Sage-Interaction achieves an accuracy of 83.73 on Llama Questions and a quality score of 4.40/5 on AlpacaEval. These results are competitive with other open-source models, while its AlpacaEval score is higher than all listed open-source baselines.

\begin{figure}[t]
    \centering
    \begingroup
    \renewcommand{\arraystretch}{1.28}
    \resizebox{0.85\linewidth}{!}{%
    \begin{tabular}{@{}l*{6}{c}@{}}
    \toprule
    & \textbf{Ours} & \multicolumn{5}{c}{\textbf{Open-source}} \\ 
    \cmidrule(lr){2-2}\cmidrule(lr){3-7}
    & \makecell{Sage-\\Interaction} & \makecell{MiniCPM-\\o 4.5} & \makecell{Realtime-\\Venus} & \makecell{Qwen3-\\Omni-30B-A3B} & \makecell{Joy-AI-\\Interaction} & VideoChat3 \\ 
    \midrule
    \makecell[l]{\textbf{Charades}\\ \footnotesize{mIoU}$\uparrow$} & \rbest{21.6} & 0.9 & 1.8 & -- & 10.1 & 6.0 \\ 
    \makecell[l]{\textbf{ProactiveVideoQA}\\ \footnotesize{PAUC}$\uparrow$} & \rbest{42.3} & 30.9 & 29.6 & -- & 30.7 & 32.1 \\ 
    \makecell[l]{\textbf{StreamingBench}\\ \footnotesize{Accuracy}$\uparrow$} & \rmodel{69.1} & 68.0 & \rbest{70.2} & 64.3 & 63.3 & 60.2 \\ 
    \makecell[l]{\textbf{Daily-Omni}\\ \footnotesize{Accuracy}$\uparrow$} & \rmodel{80.1} & 79.4 & \rbest{81.3} & 72.6 & 54.1 & 56.2 \\
    \makecell[l]{\textbf{WorldSense}\\ \footnotesize{Accuracy}$\uparrow$} & \rmodel{52.9} & 52.0 & \rbest{54.0} & 49.6 & 43.0 & 45.8 \\ 
    \makecell[l]{\textbf{OmniVideoBench}\\ \footnotesize{Accuracy}$\uparrow$} & \rbest{41.1} & 38.2 & 39.2 & 38.4 & 36.7 & 35.2 \\ 
    \makecell[l]{\textbf{LVOmniBench}\\ \footnotesize{Accuracy}$\uparrow$} & \rbest{40.5} & 34.3 & 38.9 & 39.7 & 36.3 & 36.2 \\ 
    \bottomrule
    \end{tabular}%
    }
    \endgroup
    \caption{Evaluation of proactive response and omni video understanding. Sage-Interaction obtains the best score on four of the seven listed benchmarks and remains competitive on the three benchmarks led by Realtime-Venus.}
    \label{fig:video-results}
\end{figure}

\subsubsection{Agentic Delegation}
\label{sec:agentic-delegation-evaluation}

This evaluation measures whether the model identifies tasks that should continue in the background, constructs a useful task request, maintains the conversation while execution proceeds, and incorporates returned results. As shown in Figure~\ref{fig:delegation-results}, Sage-Interaction achieves a delegation F1 of \textbf{80.47} on Daily Delegation, substantially higher than GPT-2.1-mini (67.61), GPT-2.1 (65.69), Qwen3.5-Plus (63.35), and the other evaluated models. Its delegation quality is 4.13/5, comparable to the strongest reported systems. These results show that the model is not merely issuing more delegation requests; it is selecting tasks and producing useful delegated outcomes.

On Time Speak, Sage-Interaction obtains a delegation F1 of 85.96, second only to GPT-2.1 (xhigh) at 90.61 and higher than GPT-2.1-mini (xhigh) at 83.33. Its time-to-speech latency is 1.02~s, only 0.10~s slower than GPT-2.1 (xhigh), while being faster than Moss-Live (1.33~s), and Realtime-Venus (1.25~s). The result demonstrates that Sage-Interaction can start the foreground response quickly even when a task is handed off for background execution.

\subsubsection{Video Evaluation}
\label{sec:video-evaluation}

This evaluation measures whether the model responds at the right time as visual evidence appears and whether it accurately answers questions grounded in video. As shown in Figure~\ref{fig:video-results}, Sage-Interaction leads the proactive response comparison on both benchmarks, achieving \textbf{21.6} mIoU on Charades and \textbf{42.3} PAUC on ProactiveVideoQA. It outperforms the strongest competing systems, including JoyAI-Interaction (10.1) on Charades and VideoChat3 (32.1) on ProactiveVideoQA, as well as its MiniCPM-o 4.5 backbone. These results show that the model can actively monitor incoming video and initiate timely responses when relevant evidence emerges.

For omni video understanding, Sage-Interaction leads OmniVideoBench (\textbf{41.1}) and LVOmniBench (\textbf{40.5}), surpassing Realtime-Venus (39.2) and Qwen3-Omni-30B-A3B (39.7), and ranks second on WorldSense (52.9 vs.\ 54.0 for Realtime-Venus). On StreamingBench, which additionally evaluates streaming comprehension as video unfolds, it attains 69.1 accuracy, closely trailing Realtime-Venus (70.2). On Daily-Omni, it ranks second with 80.1 accuracy, behind Realtime-Venus (81.3) and ahead of MiniCPM-o 4.5 (79.4). Across all five benchmarks, Sage-Interaction consistently improves over MiniCPM-o 4.5, with the largest gain on LVOmniBench (from 34.3 to 40.5). Together, these results demonstrate that the model strengthens proactive visual timing while improving both streaming and general omni-modal video understanding.

\section{Conclusion}
\label{sec:conclusion}

We presented Sage-Interaction, an omni-interaction model that combines full-duplex audio-visual conversation with asynchronous task delegation.
Across our evaluations, Sage-Interaction achieves an aggregate score of 80.73 on FD-Bench V1.5, the highest among the systems in our comparison, while reaching 1.29\,s turn-taking latency. It also performs strongly on delegation, attaining an F1 score of 80.47 on Daily Delegation and 85.96 on TimeSpeak, with a time-to-speech latency of 1.02\,s. On video benchmarks, it leads the compared systems on four of seven evaluations. Together, these findings show the potential of combining continuous multimodal interaction with background task execution in a single assistant system.

\section{Limitation}
Currently, because Sage-Interaction relies primarily on post-training without modifying the underlying architecture, its response latency remains constrained above the 1-second threshold. In future work, we plan to move beyond post-training existing open-source backbones toward end-to-end training of Sage-Interaction, unifying pre-training and post-training alongside architectural optimizations. This shift will enable us to build a proprietary omni-modal foundation model and co-scale both model size and training data, ultimately enhancing real-time interaction performance and inference speed.
\section*{Acknowledgement}
\label{sec:acknowledgement}

This work was supported by the Shanghai Artificial Intelligence Laboratory. 
We would like to extend our special thanks to the developers and maintainers of the following open-source projects, which have been critical to the implementation of this work. This includes MiniCPM-o 4.5 \citep{cui2026minicpmo45}, Qwen3-TTS \cite{qwen3tts}, Qwen3-ASR~\citep{qwen3asr}, Whisper\cite{radford2023whisper}, and DeepSeek-V4 \cite{dsv4.1flash} and so on, which provided the foundational base models and data for our research.






\bibliographystyle{plainnat}
{\raggedright\bibliography{refs,audio_refs}}

@article{fdbenchv15,
  title = {{Full-Duplex-Bench v1.5}: Evaluating Overlap Handling for Full-Duplex Speech Models},
  author = {Lin, Guan-Ting and Kuan, Shih-Yun Shan and Wang, Qirui and Lian, Jiachen and Li, Tingle and Watanabe, Shinji and Lee, Hung-yi},
  journal = {arXiv preprint arXiv:2507.23159},
  year = {2025},
  note = {Accepted by ICASSP 2026},
  url = {https://arxiv.org/abs/2507.23159}
}

@inproceedings{nachmani2024spectron,
  title = {Spoken Question Answering and Speech Continuation Using Spectrogram-Powered {LLM}},
  author = {Nachmani, Eliya and Levkovitch, Alon and Hirsch, Roy and Salazar, Julian and Asawaroengchai, Chulayuth and Mariooryad, Soroosh and Rivlin, Ehud and Skerry-Ryan, RJ and Ramanovich, Michelle Tadmor},
  booktitle = {International Conference on Learning Representations},
  year = {2024},
  url = {https://arxiv.org/abs/2305.15255}
}

@misc{alpaca_eval,
  title = {{AlpacaEval}: An Automatic Evaluator of Instruction-following Models},
  author = {Li, Xuechen and Zhang, Tianyi and Dubois, Yann and Taori, Rohan and Gulrajani, Ishaan and Guestrin, Carlos and Liang, Percy and Hashimoto, Tatsunori B.},
  year = {2023},
  url = {https://github.com/tatsu-lab/alpaca_eval}
}

@article{chen2024voicebench,
  title = {{VoiceBench}: Benchmarking {LLM}-Based Voice Assistants},
  author = {Chen, Yiming and Yue, Xianghu and Zhang, Chen and Gao, Xiaoxue and Tan, Robby T. and Li, Haizhou},
  journal = {arXiv preprint arXiv:2410.17196},
  year = {2024},
  url = {https://arxiv.org/abs/2410.17196}
}

@misc{openmoss2026mosslive, title={{MOSS-Live}: A Full-Duplex Real-Time Interaction System}, author={{OpenMOSS}}, year={2026}, url={https://github.com/OpenMOSS/MOSS-Live}}

@misc{openai2026realtime21, title={{GPT-Realtime-2.1}: Model Documentation}, author={{OpenAI}}, year={2026}, url={https://developers.openai.com/api/docs/models/gpt-realtime-2.1}, note={Accessed November 24, 2026}}

@misc{thinkingmachines2026interaction,
  author = {{Thinking Machines Lab}},
  title = {Interaction Models: A Scalable Approach to Human-{AI} Collaboration},
  year = {2026},
  month = may,
  howpublished = {\url{https://thinkingmachines.ai/blog/interaction-models/}},
  note = {Published May 11, 2026; accessed October 30, 2026}
}

@misc{xu2025qwen3omni,
  author = {Xu, Jin and Guo, Zhifang and Hu, Hangrui and others},
  title = {{Qwen3-Omni} Technical Report},
  year = {2025},
  eprint = {2509.17765},
  archivePrefix = {arXiv},
  howpublished = {\url{https://arxiv.org/abs/2509.17765}}
}

@misc{defossez2024moshi,
  author = {D{\'e}fossez, Alexandre and Mazar{\'e}, Laurent and Orsini, Manu and others},
  title = {{Moshi}: A Speech-Text Foundation Model for Real-Time Dialogue},
  year = {2024},
  eprint = {2410.00037},
  archivePrefix = {arXiv},
  howpublished = {\url{https://arxiv.org/abs/2410.00037}}
}

@misc{cui2026minicpmo45,
  author = {Cui, Junbo and Xu, Bokai and Wang, Chongyi and others},
  title = {{MiniCPM-o 4.5}: Towards Real-Time Full-Duplex Omni-Modal Interaction},
  year = {2026},
  eprint = {2604.27393},
  archivePrefix = {arXiv},
  howpublished = {\url{https://arxiv.org/abs/2604.27393}}
}

@misc{venusteam2026realtimevenus,
  author = {{Venus Team}},
  title = {{Realtime-Venus}: A Full-Duplex Interaction System with Asynchronous Delegation},
  year = {2026},
  eprint = {2609.13814},
  archivePrefix = {arXiv},
  howpublished = {\url{https://arxiv.org/abs/2609.13814}}
}

@misc{qwen2026qwen35omni,
  author = {{Qwen Team}},
  title = {{Qwen3.5-Omni} Realtime API},
  year = {2026},
  howpublished = {\url{https://help.aliyun.com/en/model-studio/realtime}},
  note = {Alibaba Cloud Model Studio documentation}
}

@misc{openai2026realtime,
  author = {{OpenAI}},
  title = {Realtime Models and Conversations},
  year = {2026},
  howpublished = {\url{https://developers.openai.com/api/docs/guides/realtime-conversations}}
}

@misc{google2026geminilive,
  author = {{Google}},
  title = {{Gemini Live API} Overview},
  year = {2026},
  howpublished = {\url{https://ai.google.dev/gemini-api/docs/live-api}}
}

@misc{volcengine2026seeduplex,
  author = {{Volcengine}},
  title = {Doubao Seeduplex Full-Duplex Realtime Speech Model},
  year = {2026},
  howpublished = {\url{https://docs.volcengine.com/docs/doubao-voice/end-to-end-real-time-voice-full-duplex-version?lang=en}}
}

@misc{streamo,
      title={Streaming Video Instruction Tuning}, 
      author={Jiaer Xia and Peixian Chen and Mengdan Zhang and Xing Sun and Kaiyang Zhou},
      year={2026},
      eprint={2512.21334},
      archivePrefix={arXiv},
      primaryClass={cs.CV},
      url={https://arxiv.org/abs/2512.21334}, 
}

@misc{joyaiinteraction,
      title={JoyAI-VL-Interaction: Real-Time Vision-Language Interaction Intelligence}, 
      author={Dingyu Yao and Junhao Zhou and Chenxu Yang and Chuanyu Qin and Xiangyu Zeng and Yifei Li and Haowen Hou and Zheming Liang and Congcong Wang and Kaiwen Tuo and Jun Zhang and Yuhan Zhu and Yuhang Cao and Shenglong Ye and Shuai Xie and Shuhuan Gu and Haoyang Huang and Qingyi Si and Nan Duan and Jiaqi Wang},
      year={2026},
      eprint={2606.14777},
      archivePrefix={arXiv},
      primaryClass={cs.CV},
      url={https://arxiv.org/abs/2606.14777}, 
}

@misc{onestreamer,
      title={OneStreamer: Unifying Perception, Memory, and Proactive Response in Streaming Video Interaction}, 
      author={Xiangyu Zeng and Yuandong Yang and Zhiqiu Zhang and Yuhan Zhu and Xinhao Li and Qingyi Si and Dingyu Yao and Changlian Ma and Haoran Chen and Xinyu Chen and Yansong Shi and Junhao Zhou and Yifei Li and Jun Zhang and Chuanyu Qin and Chenxu Yang and Xinlei Yu and Kun Ouyang and Yuchen Shao and Qianshan Wei and Changhai Zhou and Jun Gao and Jiaqi Wang and Limin Wang},
      year={2026},
      eprint={2610.01762},
      archivePrefix={arXiv},
      primaryClass={cs.CV},
      url={https://arxiv.org/abs/2610.01762}, 
}

@misc{omnivideo100k,
      title={OmniVideo-100K: A Dataset for Audio-Visual Reasoning through Structured Scripts and Evidence Chains}, 
      author={Xinyue Cai and Chaoyou Fu and Yi-Fan Zhang and Ran He and Caifeng Shan},
      year={2026},
      eprint={2606.14702},
      archivePrefix={arXiv},
      primaryClass={cs.CV},
      url={https://arxiv.org/abs/2606.14702}, 
}

@misc{avdc,
      title={Auto-ACD: A Large-scale Dataset for Audio-Language Representation Learning}, 
      author={Luoyi Sun and Xuenan Xu and Mengyue Wu and Weidi Xie},
      year={2024},
      eprint={2309.11500},
      archivePrefix={arXiv},
      primaryClass={cs.SD},
      url={https://arxiv.org/abs/2309.11500}, 
}

@misc{asid1m,
      title={Towards Universal Video MLLMs with Attribute-Structured and Quality-Verified Instructions}, 
      author={Yunheng Li and Hengrui Zhang and Meng-Hao Guo and Wenzhao Gao and Shaoyong Jia and Shaohui Jiao and Qibin Hou and Ming-Ming Cheng},
      year={2026},
      eprint={2602.13013},
      archivePrefix={arXiv},
      primaryClass={cs.CV},
      url={https://arxiv.org/abs/2602.13013}, 
}

@misc{streamforest,
      title={StreamForest: Efficient Online Video Understanding with Persistent Event Memory}, 
      author={Xiangyu Zeng and Kefan Qiu and Qingyu Zhang and Xinhao Li and Jing Wang and Jiaxin Li and Ziang Yan and Kun Tian and Meng Tian and Xinhai Zhao and Yi Wang and Limin Wang},
      year={2025},
      eprint={2509.24871},
      archivePrefix={arXiv},
      primaryClass={cs.CV},
      url={https://arxiv.org/abs/2509.24871}, 
}

@misc{vst,
      title={Video Streaming Thinking: VideoLLMs Can Watch and Think Simultaneously}, 
      author={Yiran Guan and Liang Yin and Dingkang Liang and Jianzhong Ju and Zhenbo Luo and Jian Luan and Yuliang Liu and Xiang Bai},
      year={2026},
      eprint={2603.12262},
      archivePrefix={arXiv},
      primaryClass={cs.CV},
      url={https://arxiv.org/abs/2603.12262}, 
}

@misc{timelens,
      title={TimeLens: Rethinking Video Temporal Grounding with Multimodal LLMs}, 
      author={Jun Zhang and Teng Wang and Yuying Ge and Yixiao Ge and Xinhao Li and Ying Shan and Limin Wang},
      year={2026},
      eprint={2512.14698},
      archivePrefix={arXiv},
      primaryClass={cs.CV},
      url={https://arxiv.org/abs/2512.14698}, 
}

@misc{scivideobench,
      title={SciVideoBench: Benchmarking Scientific Video Reasoning in Large Multimodal Models}, 
      author={Andong Deng and Taojiannan Yang and Shoubin Yu and Lincoln Spencer and Mohit Bansal and Chen Chen and Serena Yeung-Levy and Xiaohan Wang},
      year={2025},
      eprint={2510.08559},
      archivePrefix={arXiv},
      primaryClass={cs.CV},
      url={https://arxiv.org/abs/2510.08559}, 
}

@misc{expvid,
      title={ExpVid: A Benchmark for Experiment Video Understanding and Reasoning}, 
      author={Yicheng Xu and Yue Wu and Jiashuo Yu and Ziang Yan and Tianxiang Jiang and Yinan He and Qingsong Zhao and Kai Chen and Yu Qiao and Limin Wang and Manabu Okumura and Yi Wang},
      year={2025},
      eprint={2510.11606},
      archivePrefix={arXiv},
      primaryClass={cs.CV},
      url={https://arxiv.org/abs/2510.11606}, 
}

@misc{finebio,
      title={FineBio: A Fine-Grained Video Dataset of Biological Experiments with Hierarchical Annotation}, 
      author={Takuma Yagi and Misaki Ohashi and Yifei Huang and Ryosuke Furuta and Shungo Adachi and Toutai Mitsuyama and Yoichi Sato},
      year={2024},
      eprint={2402.00293},
      archivePrefix={arXiv},
      primaryClass={cs.CV},
      url={https://arxiv.org/abs/2402.00293}, 
}

@misc{probio,
      title={ProBio: A Protocol-guided Multimodal Dataset for Molecular Biology Lab}, 
      author={Jieming Cui and Ziren Gong and Baoxiong Jia and Siyuan Huang and Zilong Zheng and Jianzhu Ma and Yixin Zhu},
      year={2023},
      eprint={2311.00556},
      archivePrefix={arXiv},
      primaryClass={cs.CV},
      url={https://arxiv.org/abs/2311.00556}, 
}

@misc{physlab,
      title={PhysLab: A Benchmark Dataset for Multi-Granularity Visual Parsing of Physics Experiments}, 
      author={Minghao Zou and Qingtian Zeng and Yongping Miao and Shangkun Liu and Zilong Wang and Hantao Liu and Wei Zhou},
      year={2025},
      eprint={2506.06631},
      archivePrefix={arXiv},
      primaryClass={cs.CV},
      url={https://arxiv.org/abs/2506.06631}, 
}

@misc{dsv4.1flash,
      title={DeepSeek-V4.1-Flash: Pushing the Limits of KV Cache Compression}, 
      author={DeepSeek-AI. 
      
      },
      year={2026},
      eprint={2609.19969},
      archivePrefix={arXiv},
      primaryClass={cs.CL},
      url={https://arxiv.org/abs/2609.19969}, 
}

@misc{streamov,
      title={StreamOV: Streaming Omni-Video Understanding via Evidence-Guided Memory and Response Triggering}, 
      author={Ming Xie and Zizheng Huang and Xudong Tan and Chao Wang and Xiangyu Zeng and Wenxiao Wu and Tao Chen and Limin Wang and Yanwei Fu},
      year={2026},
      eprint={2605.25621},
      archivePrefix={arXiv},
      primaryClass={cs.CV},
      url={https://arxiv.org/abs/2605.25621}, 
}

@inproceedings{rastogi2020sgd,
  author = {Rastogi, Abhinav and Zang, Xiaoxue and Sunkara, Srinivas and Gupta, Raghav and Khaitan, Pranav},
  title = {Towards Scalable Multi-Domain Conversational Agents: The Schema-Guided Dialogue Dataset},
  booktitle = {Proceedings of the AAAI Conference on Artificial Intelligence},
  volume = {34},
  number = {05},
  pages = {8689--8696},
  year = {2020}
}

@inproceedings{byrne2019taskmaster,
  title = {{Taskmaster-1}: Toward a Realistic and Diverse Dialog Dataset},
  author = {Byrne, Bill and Krishnamoorthi, Karthik and Sankar, Chinnadhurai and Neelakantan, Arvind and Goodrich, Ben and Duckworth, Daniel and Yavuz, Semih and Dubey, Amit and Kim, Kyu-Young and Cedilnik, Andy},
  booktitle = {Proceedings of EMNLP-IJCNLP},
  pages = {4516--4525},
  publisher = {Association for Computational Linguistics},
  year = {2019},
  doi = {10.18653/v1/D19-1459},
  url = {https://aclanthology.org/D19-1459/}
}

@inproceedings{chen2021abcd,
  author = {Chen, Derek and Chen, Howard and Yang, Yi and Lin, Alexander and Yu, Zhou},
  title = {Action-Based Conversations Dataset: A Corpus for Building More In-Depth Task-Oriented Dialogue Systems},
  booktitle = {Proceedings of the 2021 Conference of the North American Chapter of the Association for Computational Linguistics: Human Language Technologies},
  pages = {3002--3017},
  year = {2021}
}

@inproceedings{zang2020multiwoz22,
  author = {Zang, Xiaoxue and Rastogi, Abhinav and Sunkara, Srinivas and Gupta, Raghav and Zhang, Jianguo and Chen, Jindong},
  title = {{MultiWOZ} 2.2: A Dialogue Dataset with Additional Annotation Corrections and State Tracking Baselines},
  booktitle = {Proceedings of the 2nd Workshop on Natural Language Processing for Conversational AI},
  pages = {109--117},
  year = {2020}
}

@inproceedings{kopf2023oasst,
  author = {K{\"o}pf, Andreas and Kilcher, Yannic and von R{\"u}tte, Dimitri and Anagnostidis, Sotiris and Tam, Zhi-Rui and Stevens, Keith and Barhoum, Abdullah and Duc, Nguyen Minh and Stanley, Oliver and Nagyfi, Rich{\'a}rd and others},
  title = {{OpenAssistant} Conversations -- Democratizing Large Language Model Alignment},
  booktitle = {Advances in Neural Information Processing Systems (Datasets and Benchmarks Track)},
  year = {2023}
}

@inproceedings{radford2023whisper,
  author = {Radford, Alec and Kim, Jong Wook and Xu, Tao and Brockman, Greg and McLeavey, Christine and Sutskever, Ilya},
  title = {Robust Speech Recognition via Large-Scale Weak Supervision},
  booktitle = {Proceedings of the 40th International Conference on Machine Learning},
  pages = {28492--28518},
  year = {2023}
}

@misc{streamaudio,
  title = {{StreamAudio-2M}},
  key = {StreamAudio},
  howpublished = {\url{https://huggingface.co/datasets/zhifeixie/StreamAudio-2M}}
}

@misc{everydayconversations,
  title = {{Everyday Conversations: llama3.1-2k}},
  key = {Everyday Conversations},
  howpublished = {\url{https://huggingface.co/datasets/HuggingFaceTB/everyday-conversations-llama3.1-2k}}
}

@misc{webquestions,
  title = {{WebQuestions}},
  key = {WebQuestions},
  howpublished = {\url{https://huggingface.co/datasets/stanfordnlp/web_questions}}
}

@article{fdbenchturntaking,
  title = {{Full-Duplex-Bench}: A Benchmark to Evaluate Full-duplex Spoken Dialogue Models on Turn-taking Capabilities},
  author = {Lin, Guan-Ting and Lian, Jiachen and Li, Tingle and Wang, Qirui and Anumanchipalli, Gopala and Liu, Alexander H. and Lee, Hung-yi},
  journal = {arXiv preprint arXiv:2503.04721},
  year = {2025},
  url = {https://arxiv.org/abs/2503.04721}
}

@article{duplexgen,
  title = {{DuplexGen}: Adaptive Synthesis of Human-AI Turn-Taking Dialogues},
  author = {Kim, Takyoung and Kim, Kang-wook and Woo, Sang Hoon and Hirschberg, Julia and Kim, Gunhee and Hakkani-T{\"u}r, Dilek},
  journal = {arXiv preprint arXiv:2607.26178},
  year = {2026},
  url = {https://arxiv.org/abs/2607.26178}
}

@article{qwen3tts,
  title = {{Qwen3-TTS} Technical Report},
  author = {Hu, Hangrui and Zhu, Xinfa and He, Ting and Guo, Dake and Zhang, Bin and Wang, Xiong and Guo, Zhifang and Jiang, Ziyue and Hao, Hongkun and Guo, Zishan and Zhang, Xinyu and Zhang, Pei and Yang, Baosong and Xu, Jin and Zhou, Jingren and Lin, Junyang},
  journal = {arXiv preprint arXiv:2601.15621},
  year = {2026},
  url = {https://arxiv.org/abs/2601.15621}
}

@article{qwen3asr,
  title = {{Qwen3-ASR} Technical Report},
  author = {Shi, Xian and Wang, Xiong and Guo, Zhifang and Wang, Yongqi and Zhang, Pei and Zhang, Xinyu and Guo, Zishan and Hao, Hongkun and Xi, Yu and Yang, Baosong and Xu, Jin and Zhou, Jingren and Lin, Junyang},
  journal = {arXiv preprint arXiv:2601.21337},
  year = {2026},
  url = {https://arxiv.org/abs/2601.21337}
}

@misc{sciq,
  title = {{SciQ}},
  key = {SciQ},
  howpublished = {\url{https://huggingface.co/datasets/allenai/sciq}}
}

@misc{scieval,
  title = {{SciEval}},
  key = {SciEval},
  howpublished = {\url{https://github.com/OpenDFM/SciEval}}
}

@misc{textbookreasoning,
  title = {{TextbookReasoning}},
  key = {TextbookReasoning},
  howpublished = {\url{https://huggingface.co/datasets/MegaScience/TextbookReasoning}}
}

@misc{hendrycksmath,
  title = {{MATH Dataset}},
  key = {MATH Dataset},
  howpublished = {\url{https://github.com/hendrycks/math}}
}

@misc{scirecipe,
  title = {{SciRecipe}},
  key = {SciRecipe},
  howpublished = {\url{https://huggingface.co/datasets/manglu3935/SciRecipe}}
}

@misc{minimaxm31flash,
  title = {{MiniMax M3.1 Flash}: Redefining Agent Performance and Cost},
  author = {{MiniMax}},
  year = {2026},
  month = oct,
  howpublished = {\url{https://www.minimax.io/blog/minimax-m31f}},
  note = {Official model announcement}
}

@misc{charades,
      title={Hollywood in Homes: Crowdsourcing Data Collection for Activity Understanding}, 
      author={Gunnar A. Sigurdsson and Gül Varol and Xiaolong Wang and Ali Farhadi and Ivan Laptev and Abhinav Gupta},
      year={2016},
      eprint={1604.01753},
      archivePrefix={arXiv},
      primaryClass={cs.CV},
      url={https://arxiv.org/abs/1604.01753}, 
}

@misc{pvqa,
      title={ProactiveVideoQA: A Comprehensive Benchmark Evaluating Proactive Interactions in Video Large Language Models}, 
      author={Yueqian Wang and Xiaojun Meng and Yifan Wang and Huishuai Zhang and Dongyan Zhao},
      year={2025},
      eprint={2507.09313},
      archivePrefix={arXiv},
      primaryClass={cs.CV},
      url={https://arxiv.org/abs/2507.09313}, 
}

@misc{streamingbench,
      title={StreamingBench: Assessing the Gap for MLLMs to Achieve Streaming Video Understanding}, 
      author={Junming Lin and Zheng Fang and Chi Chen and Zihao Wan and Fuwen Luo and Peng Li and Yang Liu and Maosong Sun},
      year={2024},
      eprint={2411.03628},
      archivePrefix={arXiv},
      primaryClass={cs.CV},
      url={https://arxiv.org/abs/2411.03628}, 
}

@misc{dailyomni,
      title={{Daily-Omni}: Towards Audio-Visual Reasoning with Temporal Alignment across Modalities},
      author={Ziwei Zhou and Rui Wang and Zuxuan Wu and Yu-Gang Jiang},
      year={2026},
      eprint={2505.17862},
      archivePrefix={arXiv},
      primaryClass={cs.AI},
      url={https://arxiv.org/abs/2505.17862},
}

@misc{worldsense,
      title={WorldSense: Evaluating Real-world Omnimodal Understanding for Multimodal LLMs}, 
      author={Jack Hong and Shilin Yan and Jiayin Cai and Xiaolong Jiang and Yao Hu and Weidi Xie},
      year={2026},
      eprint={2502.04326},
      archivePrefix={arXiv},
      primaryClass={cs.CV},
      url={https://arxiv.org/abs/2502.04326}, 
}

@misc{omnivideobench,
      title={OmniVideoBench: Towards Audio-Visual Understanding Evaluation for Omni MLLMs}, 
      author={Caorui Li and Yu Chen and Yiyan Ji and Jin Xu and Zhenyu Cui and Shihao Li and Yuanxing Zhang and Wentao Wang and Zhenghao Song and Dingling Zhang and Ying He and Haoxiang Liu and Yuxuan Wang and Qiufeng Wang and Jiafu Tang and Zhenhe Wu and Jiehui Luo and Zhiyu Pan and Weihao Xie and Chenchen Zhang and Zhaohui Wang and Jiayi Tian and Yanghai Wang and Zhe Cao and Minxin Dai and Ke Wang and Runzhe Wen and Yinghao Ma and Yaning Pan and Sungkyun Chang and Termeh Taheri and Haiwen Xia and Christos Plachouras and Emmanouil Benetos and Yizhi Li and Ge Zhang and Jian Yang and Tianhao Peng and Zili Wang and Minghao Liu and Junran Peng and Zhaoxiang Zhang and Jiaheng Liu},
      year={2026},
      eprint={2510.10689},
      archivePrefix={arXiv},
      primaryClass={cs.AI},
      url={https://arxiv.org/abs/2510.10689}, 
}

@misc{lvomnibench,
      title={LVOmniBench: Pioneering Long Audio-Video Understanding Evaluation for Omnimodal LLMs}, 
      author={Keda Tao and Yuhua Zheng and Jia Xu and Wenjie Du and Kele Shao and Hesong Wang and Xueyi Chen and Xin Jin and Junhan Zhu and Bohan Yu and Weiqiang Wang and Jian Liu and Can Qin and Yulun Zhang and Ming-Hsuan Yang and Huan Wang},
      year={2026},
      eprint={2603.19217},
      archivePrefix={arXiv},
      primaryClass={cs.CV},
      url={https://arxiv.org/abs/2603.19217}, 
}

@misc{videochat3,
      title={VideoChat3: Fully Open Video MLLM for Efficient and Generalist Video Understanding}, 
      author={Xinhao Li and Yuhan Zhu and Xiangyu Zeng and Yuhao Dong and Haoning Wu and Zhiqiu Zhang and Yuandong Yang and Changlian Ma and Qingyu Zhang and Yansong Shi and Xinyu Chen and Haoran Chen and Zizheng Huang and Jun Zhang and Kun Ouyang and Lin Sui and Ziang Yan and Yicheng Xu and Chenting Wang and Yinan He and Hongjie Zhang and Yi Wang and Yu Qiao and Yali Wang and Ziwei Liu and Kai Chen and Limin Wang},
      year={2026},
      eprint={2607.14935},
      archivePrefix={arXiv},
      primaryClass={cs.CV},
      url={https://arxiv.org/abs/2607.14935}, 
}

@misc{gong2026mosstts,
  title        = {MOSS-TTS Technical Report},
  author       = {Gong, Yitian and Jiang, Botian and Zhao, Yiwei and Yuan, Yucheng and Chen, Kuangwei and Jiang, Yaozhou and Chang, Cheng and Hong, Dong and Chen, Mingshu and Li, Ruixiao and Zhang, Yiyang and Gao, Yang and Chen, Hanfu and Chen, Ke and Yang, Xiaogui and Zhang, Yuqian and Huang, Kexin and Lin, ZhengYuan and Yu, Kang and Chen, Ziqi and Wang, Jin and Fei, Zhaoye and Cheng, Qinyuan and Li, Shimin and Qiu, Xipeng},
  year         = {2026},
  eprint       = {2603.18090},
  archivePrefix= {arXiv},
  primaryClass = {cs.SD},
  url          = {https://arxiv.org/abs/2603.18090}, 
}
\end{document}